\newif\ifreview
\ifreview
  \documentclass[preprint,3p,review,12pt,authoryear]{elsarticle}
\else
  \documentclass[final,3p,times,authoryear]{elsarticle}
\fi
\usepackage{lmodern}
\usepackage[utf8]{inputenc}
\usepackage{amssymb}
\usepackage{amsmath}
\usepackage{booktabs}
\usepackage{multirow}
\usepackage{xcolor}
\usepackage{subcaption}
\usepackage{tikz}
\usetikzlibrary{positioning,fit,arrows.meta,backgrounds,calc,decorations.pathreplacing}
\usepackage{orcidlink}
\usepackage{hyperref}
\hypersetup{hidelinks}

\ifreview
  \usepackage{lineno}
  \linenumbers 
\fi

\ifreview
  \makeatletter
  \g@addto@macro\@floatboxreset{\normalsize}
  \makeatother
  \AtBeginDocument{}
\fi

\definecolor{serieA}{HTML}{2A78D6}
\definecolor{serieB}{HTML}{EB6834}
\definecolor{serieC}{HTML}{1BAF7A}
\definecolor{ink2}{HTML}{52514E}
\definecolor{grid}{HTML}{D9D8D4}

\newcommand{\tablaN}[1]{{\footnotesize\setlength{\tabcolsep}{4.5pt}\let\footnotesize\scriptsize\input{#1}}}

\journal{Applied Ocean Research}

\begin{document}

\begin{frontmatter}

\title{A Competitive Mean Absolute Error Does Not Demonstrate Localization: Control Protocol and Benchmarks for Sensor-Agnostic Underwater Acoustic Localization With Prior-Data Fitted Networks}

\author[upm]{Fernando Fernández Salvador\orcidlink{0009-0006-1000-4146}\texorpdfstring{\corref{cor1}}{}}
\ead{fernando.fsalvador@upm.es}
\author[kit]{Philipp Dahlinger}
\author[upm]{Juan Parras\orcidlink{0000-0002-7028-3179}}
\author[kit]{Gerhard Neumann}

\cortext[cor1]{Corresponding author.}

\affiliation[upm]{organization={Information Processing and Telecommunications Center, ETSI Telecomunicación, Universidad Politécnica de Madrid},
  addressline={Avda. Complutense, 30},
  city={Madrid},
  postcode={28040},
  state={Madrid},
  country={Spain}}

\affiliation[kit]{organization={Autonomous Learning Robots, Karlsruhe Institute of Technology},
  city={Karlsruhe},
  country={Germany}}

\begin{abstract}
Learned underwater acoustic localizers are usually compared by their mean absolute error (MAE). On a simulated benchmark, however, a competitive MAE does not show that a model localizes from the acoustics: it can also be reached through shortcuts the generator leaves open, such as recognizing source trajectories seen in training or extrapolating a track. We exhibit two models whose MAEs differ by only 11\% but whose mechanisms are opposite. Replacing the acoustic signal with noise multiplies the error of the first by 24 and leaves the second unchanged, whereas shuffling the context multiplies the error of the second by ten. We propose a control protocol that separates such models. Input-side controls test whether a trained model uses its acoustic features and the order of its context. A data-side control retrains it with the repeated trajectories removed. Two benchmarks give every deployment its own trajectories and hold out one factor each, the hydrophone layout and the propagation environment. We apply the protocol to Neural Processes with and without a spatial front end that makes them agnostic to the number and order of hydrophones. Trained on the same data, a recurrent model ignores the acoustics without this front end and uses them with it. A Prior-Data Fitted Network with the same front end uses the acoustics and generalizes to unseen deployments and environments. It matches the error of the strongest recurrent model, but does not depend on the order of its context: breaking that order multiplies the recurrent model's error by more than six while leaving the PFN's unchanged.
\end{abstract}


\end{frontmatter}

\section{Introduction}
An autonomous underwater vehicle that must know where it is, or a shore station that must know where a vehicle is, needs a position fix without satellite navigation \citep{paull2014auv}. One way to obtain it is passive acoustic localization: a small array of hydrophones only listens to the sound the source emits, with no interrogation signal and no transponder reply, and the position is inferred from the received field \citep{baggeroer1993mfp,niu2017ml}. The classical treatment assumes that the array geometry is known and fixed \citep{krim1996array,baggeroer1993mfp}, but field practice may depart from that: hydrophones are dropped from a boat, drift on their moorings \citep{dosso1998ael}, are recovered, and are redeployed in a different pattern. Each deployment is, in effect, a new sensor arrangement.

This is what makes the problem well suited to Neural Processes (NPs) \citep{garnelo2018cnp,garnelo2018np}. Here, each new sensor deployment constitutes a new task, and NPs generalize well to unseen tasks (i.e., unseen deployments) by conditioning on a small context set. In our setting, the context set consists of the observed positions of the tracked object during the first minutes of a transit, and the remainder of the transit forms the target set. In contrast to regression networks trained for one fixed deployment \citep{Parras2019}, whose input is tied to the sensors of that deployment, context-conditioned models can be deployed on sensor arrays that were not seen during training.

A standard Neural Process cannot do this without modification \citep{fernandez_anp}. Its encoder receives each observation as one fixed-length vector, so the measurements of the hydrophones are concatenated in a fixed order: the model is tied to one sensor count and one numbering, and it has no notion of where the sensors are. Moved to a different array, it reads an input it was never trained on. To remove this limitation, we replace the input layer with a spatial front end that provides a representation that does not depend on the order in which the sensors are listed, nor on how many there are. A model with this front end can be placed in an array it has never seen and accepts any number of hydrophones, degrading gracefully when one or two drop out.

A second, more fundamental problem is validation: telling whether a model has learned to localize from the acoustic features or has instead memorized the trajectories. The field reports the mean absolute error (MAE) \citep{liu2019ensemble,chen2021cnnrange}, and on a simulated benchmark, the MAE can be driven down by machinery that has nothing to do with acoustics: extrapolating the geometry of a trajectory from the context points or recognizing a path the model has seen before. Those models are not useless, but they are not performing true localization, and there is no reason to expect them to transfer to a source that moves differently. Nothing in an MAE column distinguishes the two cases. Standard performance metrics are known to be blind to such differences in problem-solving strategy \citep{lapuschkin2019cleverhans}, and decision rules that score well on a benchmark yet fail to transfer have been characterized as shortcut learning \citep{geirhos2020shortcut}. Nor does a held-out set settle the question on its own: held-out deployments drawn from the same simulator offer the same shortcuts as the training ones, so a model that exploits them scores well on both. Whether a model uses its acoustic input has to be measured directly, and that measurement is the subject of this paper.

The main claim of this paper is that {\itshape a competitive MAE does not demonstrate localization: it may also have been reached by exploiting shortcuts in the structure of the benchmark}. We make the claim testable with a control protocol that asks of every trained model what its error cannot tell: whether it uses the acoustic signal, and whether part of its accuracy comes instead from the course or the repetition of the source trajectories. Applied to a family of Neural Processes, the protocol separates models that reach the same error by opposite means, and it shows that a spatial front end trained as a Prior-Data Fitted Network (PFN) \citep{muller2022pfn} localizes from the acoustics, surviving the controls that expose the flat recurrent models and generalizing to unseen deployments and unseen environments.

There are four contributions. \textbf{First}, a control protocol that separates localization from shortcut exploitation. On the input side, it measures how the error of a trained model changes when its acoustic features are replaced by noise or zeros and when the order of its context is broken, so that a ratio near one reveals an input the model does not use; on the data side, it retrains the model with the trajectory shortcut withdrawn, which rules out reading a shift in distribution as a loss of information. \textbf{Second}, two benchmarks on which no held-out trajectory has been seen in training. B1 has $10\,000$ deployments, each with its own hydrophone layout and its own source trajectories, and holds out arrays placed both inside and outside the region covered in training; B2 has $4000$ deployments on one pinned array, each in its own propagation environment, and holds out environments. Both give every deployment its own trajectories, vary one factor at a time and keep each deployment in a single split, so that no trajectory can be recognized and a held-out error measures generalization to that factor alone. \textbf{Third}, the spatial front end described above, which makes a Neural Process agnostic to the number and order of the hydrophones by representing an array as a set of position-tagged tokens instead of a fixed-order vector. Trained on the same data, a recurrent model ignores the acoustics without it and uses them with it, at a $40\%$ lower error. \textbf{Fourth}, a PFN with this front end, which the protocol shows to use the acoustics and which, unlike the recurrent models, cannot use the order of its context by construction, while generalizing to unseen deployments and unseen environments.

The rest of the paper is organized as follows. Section \ref{sec:related} reviews shortcut learning and validation beyond the error metric, sensor-agnostic localization, Neural Processes and Prior-Data Fitted Networks. Section \ref{sec:method} frames localization as learning from a context set within each deployment, and describes the PFN, the spatial front end, two ways of supplying context and the models compared. Section \ref{sec:validation} presents the control protocol: the input-side and data-side controls, the preconditions a benchmark must satisfy and the reporting by region. Section \ref{sec:setup} presents the development set, the two benchmarks and the evaluation protocol. Section \ref{sec:results} applies the controls to the development set, where a trajectory shortcut is left open on purpose, and then to the benchmarks with unseen deployments and unseen environments. Sections \ref{sec:discussion} and \ref{sec:conclusion} discuss the results and conclude the work.

\section{Related Work}
\label{sec:related}

\subsection{Shortcut Learning and Validation Beyond the Error Metric}
\label{sec:related-shortcuts}
A model can score well on a benchmark with a decision rule that does not solve the intended task and fails to transfer beyond it, a failure mode characterized as shortcut learning \citep{geirhos2020shortcut}. Such rules are invisible to the standard performance metrics: \citet{lapuschkin2019cleverhans} found classifiers that reached competitive accuracy by relying on spurious features of their data, so-called Clever Hans predictors, and exposed them only by analyzing what the models based their decisions on. Removing an input to see what a model loses has a pitfall of its own, since the modified input lies outside the training distribution, and \citet{hooker2019roar} therefore retrain the model with the input removed before measuring its importance. Two further failures concern the evaluation data and not the model: leakage between training and evaluation sets, which \citet{kapoor2023leakage} document across machine-learning-based science, and hidden stratification, in which an aggregate score conceals poor performance on a meaningful subset \citep{oakdenrayner2020hidden}. Learned underwater localizers are still compared mainly by their error on held-out data \citep{liu2019ensemble,chen2021cnnrange}. The control protocol of Section \ref{sec:validation} brings these lessons to that setting: controls on the input of the trained model, a retraining control, benchmarks without leakage, and errors reported by region.

\subsection{Sensor-Agnostic and Array-Geometry-Robust Localization}
Underwater positioning of vehicles and sources relies heavily on acoustics because satellite and radio-frequency signals attenuate rapidly in water \citep{paull2014auv}. Classical array processing estimates source parameters by fusing the temporal and spatial samples of a wavefield taken by sensors at deliberately chosen positions \citep{krim1996array,pesavento2023array}, and matched-field processing localizes a source by comparing the field measured on the array with the predictions of a propagation model \citep{baggeroer1993mfp,jensen2011coa}, both treating the geometry of the array as known. When element positions are uncertain, high-resolution array methods may degrade, and calibration procedures estimate the sensor positions, for instance, from calibration sources at known locations \citep{ng1996calibration}.

Data-driven localizers learn the map from acoustic observations to source positions directly. In ocean acoustics, \citet{niu2017ml} posed source ranging as supervised learning on normalized sample covariance matrices from a vertical line array, and subsequent work on machine learning for ocean acoustic and in-air source localization is surveyed by \citet{bianco2019mlacoustics}. Learned localizers lose accuracy when the test environment differs from the training one, and adapting them remains open \citep{kari2025adaptation}. Because the input of such a model is formed from the measurements of one specific array, the trained model is tied to that array's element count and ordering. The same limitation has been recognized in multichannel speech processing: conventional optimization-based beam-formers are invariant to the indexing and the number of microphones, whereas end-to-end networks generally are not, and transform-average-concatenate processing restores both properties through parameter sharing and pooling across channels \citep{luo2020tac}. Our proposed spatial front end follows the same principle, with set-based architectures \citep{zaheer2017deepsets,lee2019settransformer}, and its design is inspired by the spatiotemporal encoder of MaNGO \citep{dahlinger2025mango}, which summarizes a simulated mesh with one encoder shared by all nodes and a permutation-invariant aggregation over them, so that the summary does not depend on the number of nodes. To this, our front end adds cross-sensor attention before the aggregation and an explicit Fourier encoding \citep{tancik2020fourier} of the absolute position of each sensor, which informs the models of the location of each hydrophone.

\subsection{Neural Processes as Amortized Inference}
Conditional Neural Processes (CNP) \citep{garnelo2018cnp} and Neural Processes (NP) \citep{garnelo2018np} learn a map from a context set of observed input-output pairs to a predictive distribution at target inputs and are trained across many tasks. Inference for a new task is thereby amortized into a forward pass. Neural Processes tend to underfit the very context points they condition on, and Attentive Neural Processes (ANP) address this by letting each target attend to the relevant context points \citep{kim2019anp}. Later members of the family build in translation equivariance \citep{gordon2020convcnp}, replace the evidence lower bound used to train latent-variable Neural Processes with a maximum-likelihood objective \citep{foong2020convnp}, cast the problem as sequence modeling with a transformer \citep{nguyen2022tnp}, and obtain dependent predictions through autoregressive deployment \citep{bruinsma2023arcnp}. Recurrent variants carry Neural Processes over to sequential data: \citet{willi2019rnp} build conditional state-space models in which Neural Processes describe the latent state, and \citet{qin2019ranp} embed an Attentive Neural Process in a recurrent network because the permutation invariance of the encoder limits its ability to capture temporal order.

\subsection{Prior-Data Fitted Networks as Posterior-Predictive Approximation}
A Prior-Data Fitted Network \citep{muller2022pfn} is a transformer \citep{vaswani2017attention} trained on datasets sampled from a prior so that, given the observed points of a new dataset, it makes probabilistic predictions for further points in a single forward pass. PFNs can be seen as Neural Processes trained to approximate the posterior predictive distribution of the chosen prior \citep{muller2023pfns4bo}. TabPFN made the approach practical for small tabular classification problems \citep{hollmann2023tabpfn} and was later developed into a tabular foundation model \citep{hollmann2025tabpfn}. PFNs have also been used as surrogates in Bayesian optimization \citep{muller2023pfns4bo} and for learning-curve extrapolation \citep{adriaensen2023lcpfn}. \citet{nagler2023pfn} analyzes PFNs statistically and argues that their behavior can be understood without the Bayesian motivation, as predictors tuned in advance on simulated data. Their mechanism is in-context learning: adapting to a task from examples supplied in the input, without parameter updates, as observed in large language models \citep{brown2020gpt3}. Transformers trained from scratch can learn simple function classes in context \citep{garg2022icl}, and in-context learning has been explained as implicit Bayesian inference \citep{xie2022icl}. For our purposes, the prior is a physical simulator of hydrophone deployments, source trajectories and channels \citep{qarabaqi2013channel}, which makes the PFN a localizer specialized in underwater acoustics. We study not only how accurate its predictions are, but also whether they use the information in the acoustic signal.

\section{Method}
\label{sec:method}

\subsection{Formulation and the PFN}
In our setup, we call a \textbf{deployment} one placement of a ten-hydrophone array in a given environment, together with the source trajectories it records. Each deployment is a task, and for each task, we define its context set $C=\{(x_i,y_i)\}$ as the pairs of acoustic features $x_i$ recorded at a point with the source position $y_i$ known there, and its target set $T=\{x_j\}$ holds the features of the points whose positions are to be predicted. Every deterministic model in this work is trained in the same way: by maximizing the predictive log-likelihood of the target positions given the context over tasks drawn from the simulator. This is the Neural Process objective \citep{garnelo2018cnp} and also the prior-data objective of a PFN \citep{muller2022pfn}, so the deterministic baselines and the PFN differ only in architecture. Latent models add a KL term that acts as a regularizer (\ref{anx:latent}).

\begin{figure}[tbp]
\centering
\resizebox{0.8\linewidth}{!}{%
\begin{tikzpicture}[
  font=\small,
  tok/.style={line width=1.1pt, rounded corners=2pt, minimum width=11mm, minimum height=7mm, align=center},
  ctx/.style={tok, draw=serieA, fill=serieA!10},
  tgt/.style={tok, draw=serieB, fill=serieB!10},
  arr/.style={-{Stealth[length=4pt]}, draw=ink2, line width=0.7pt},
  lab/.style={font=\scriptsize, text=ink2, align=center}
]
\foreach \i/\x in {1/0, 2/1.4, 3/2.8} {
  \node[ctx] (c\i) at (\x,0) {$c_{\i}$};
  \node[lab, below=1mm of c\i] (cl\i) {$e(\mathbf{x}_{\i})$\\$+\,e(\mathbf{y}_{\i})$};
}
\foreach \j/\x in {4/5.0, 5/6.4} {
  \node[tgt] (t\j) at (\x,0) {$t_{\j}$};
  \node[lab, below=1mm of t\j] (tl\j) {$e(\mathbf{x}_{\j})$\\$+\,\mathbf{m}$};
}
\node[draw=ink2, line width=0.8pt, rounded corners=3pt, minimum width=75mm, minimum height=9mm,
      anchor=south west, align=center] (stack) at ($(c1.north west)+(0,7mm)$)
      {one transformer, $6$ blocks, masked self-attention};
\foreach \n in {c1,c2,c3,t4,t5} \draw[arr] (\n.north) -- (\n.north |- stack.south);
\foreach \j in {4,5} {
  \node[lab, text=serieB] (o\j) at ($(t\j |- stack.north)+(0,7mm)$) {$p(\mathbf{y}_{\j}\mid C)$};
  \draw[arr] (t\j |- stack.north) -- (o\j.south);
}
\draw[decorate, decoration={brace, mirror, amplitude=4pt}, draw=serieA, line width=0.7pt]
  ($(c1.west |- cl1.south)+(0,-1mm)$) -- ($(c3.east |- cl1.south)+(0,-1mm)$)
  node[midway, below=5pt, lab, text=serieA] {context\\acoustics + known position};
\draw[decorate, decoration={brace, mirror, amplitude=4pt}, draw=serieB, line width=0.7pt]
  ($(t4.west |- tl4.south)+(0,-1mm)$) -- ($(t5.east |- tl4.south)+(0,-1mm)$)
  node[midway, below=5pt, lab, text=serieB] {targets\\acoustics + learned mask $\mathbf{m}$};
\node[font=\small\bfseries, text=ink2] at (-0.9, 3.03) {(a)};
\begin{scope}[shift={(9.4,2.35)}]
  \def\s{0.55}
  \foreach \r in {0,...,4} {
    \foreach \k in {0,1,2} \fill[serieA!55] ({\k*\s},{-\r*\s}) rectangle ++(\s,-\s);
    \foreach \k in {3,4} {
      \fill[grid!45] ({\k*\s},{-\r*\s}) rectangle ++(\s,-\s);
      \node[font=\scriptsize, text=ink2] at ({\k*\s+\s/2},{-\r*\s-\s/2}) {$\times$};
    }
  }
  \draw[white, line width=0.8pt, step=\s] (0,-5*\s) grid (5*\s,0);
  \draw[ink2, line width=0.9pt] (3*\s,0.15) -- (3*\s,-5*\s-0.15);
  \foreach \k/\n in {0/c_1,1/c_2,2/c_3,3/t_4,4/t_5} {
    \node[lab] at ({\k*\s+\s/2}, 0.28) {$\n$};
    \node[lab] at (-0.30, {-\k*\s-\s/2}) {$\n$};
  }
  \node[lab] at (2.5*\s, 0.68) {key (attended to)};
  \node[lab, rotate=90] at (-0.78, -2.5*\s) {query};
  \node[font=\small\bfseries, text=ink2] at (-0.95, 0.68) {(b)};
\end{scope}
\end{tikzpicture}}
\caption{The PFN's joint readout. (a) Points $1$-$3$ are context and points $4$-$5$ targets. A context token $c_i$ adds an embedding of the known position $\mathbf{y}_i$ to the spatial front end's embedding of the acoustics $\mathbf{x}_i$. A target token $t_j$ adds instead a learned vector $\mathbf{m}$. A Gaussian head reads out each target. (b) The attention mask acts on keys only: every token may attend to the context (blue), and no token attends to a target, itself included ($\times$).}
\label{fig:mask}
\end{figure}
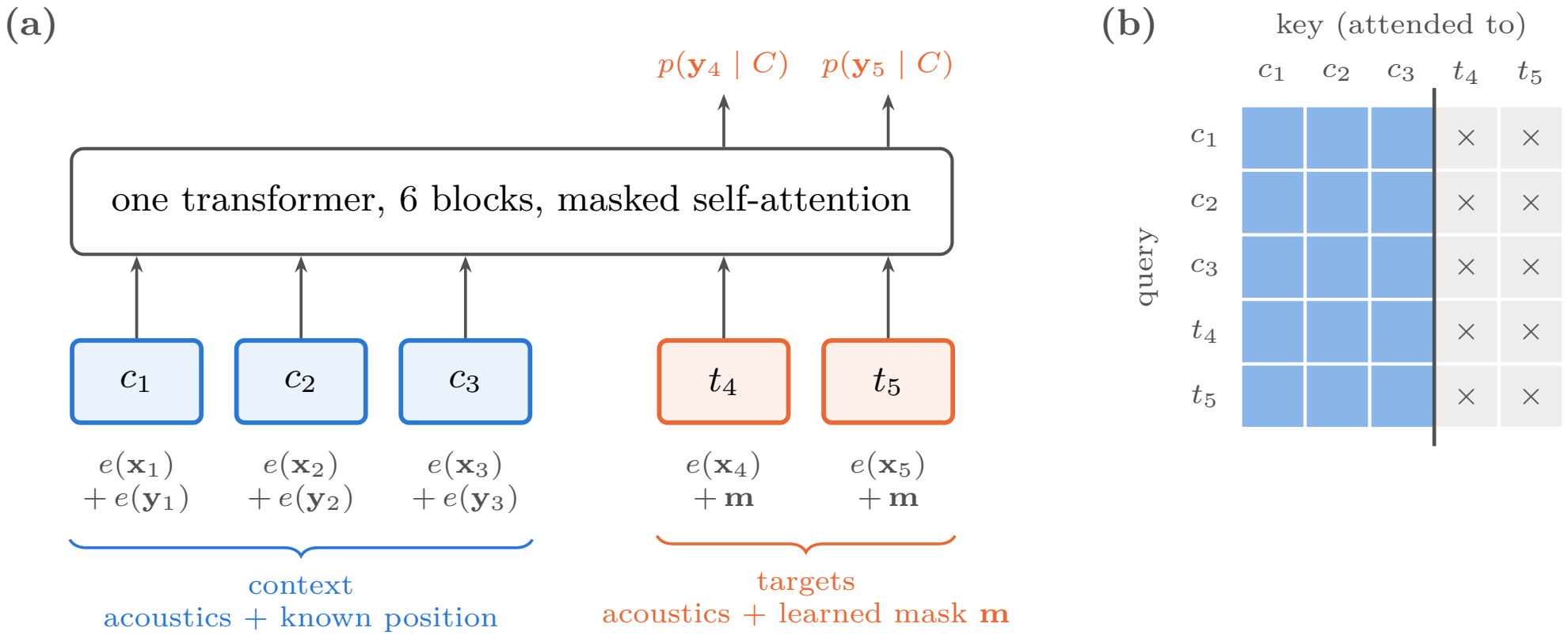

Our PFN follows TabPFN's design \citep{hollmann2023tabpfn} (Fig. \ref{fig:mask}). Context points and target points enter one transformer as a single sequence. A context token carries the acoustics of a point together with its known position, while a target token carries its acoustics and a learned vector that represents the position to be predicted. An attention mask then decides which tokens may attend to which: context points attend to one another in both directions, so the context is encoded as a set, while each target attends to the context only, never to another target and never to itself. One forward pass therefore returns an independent predictive distribution for every target, and no target can leak information into another. This is the structural difference from the ANPs \citep{kim2019anp} we compare to, which encode the context and decode the targets in separate modules.

\subsection{The Spatial Encoder}
\label{sec:spatial}

\begin{figure}[tbp]
\centering
\resizebox{0.8\linewidth}{!}{%
\begin{tikzpicture}[
  font=\small,
  box/.style={draw=grid, line width=0.8pt, rounded corners=2pt, fill=white, minimum height=8mm, inner xsep=5pt, align=center},
  new/.style={box, draw=serieA, line width=1.1pt, fill=serieA!7},
  arr/.style={-{Stealth[length=4pt]}, draw=ink2, line width=0.7pt},
  lab/.style={font=\scriptsize, text=ink2}
]

\node[box, minimum width=15mm] (x1) {$\mathbf{x}_1\in\mathbb{R}^{\tau}$};
\node[box, minimum width=15mm, below=2.5mm of x1] (x2) {$\mathbf{x}_2$};
\node[lab, below=1.6mm of x2] (dots) {$\vdots$};
\node[box, minimum width=15mm, below=1.6mm of dots] (xS) {$\mathbf{x}_S$};
\node[lab, above=1.2mm of x1, align=center] {acoustic trace\\per sensor};

\node[new, right=7mm of x2, minimum width=19mm] (tok)
     {tokenize\\\scriptsize shared linear};

\node[box, below=9mm of tok, minimum width=10mm] (pos)
     {$\mathbf{p}_s\in\mathbb{R}^{3}$};
\node[new, right=3mm of pos, minimum width=12mm] (four)
     {Fourier $\gamma(\mathbf{p}_s)$\\\scriptsize absolute meters};

\node[circle, draw=serieA, line width=1.1pt, inner sep=1.3pt,
      right=7mm of tok] (sum) {$+$};

\node[new, right=7mm of sum, minimum width=18mm] (attn)
     {cross-sensor\\attention\\\scriptsize $L$ layers};

\node[new, right=7mm of attn, minimum width=18mm] (pool)
     {attention\\pooling};

\node[box, right=7mm of pool, minimum width=15mm] (out)
     {$\mathbf{z}\in\mathbb{R}^{d}$};
\node[lab, above=1.2mm of out, align=center] {permutation\\invariant};
\node[box, below=9mm of out, minimum width=15mm] (dec)
     {decoder\\\scriptsize NP / PFN};

\foreach \n in {x1,x2,xS} \draw[arr] (\n.east) -- (tok.west);
\draw[arr] (tok) -- (sum);
\draw[arr] (pos) -- (four);
\draw[arr] (four.north) -- (sum.south);
\draw[arr] (sum) -- (attn);
\draw[arr] (attn) -- (pool);
\draw[arr] (pool) -- (out);
\draw[arr] (out) -- (dec);

\begin{scope}[on background layer]
  \node[draw=serieA!35, line width=0.7pt, dashed, rounded corners=3pt,
        inner sep=4mm, fit=(tok)(four)(attn)(pool)] (frame) {};
\end{scope}
\node[lab, text=serieA, anchor=south west] at ($(frame.north west)+(0mm,1.2mm)$)
     {New relative to a flat Neural Process};
\end{tikzpicture}}
\caption{The spatial front end. In blue, what is added to a flat Neural Process: one token per sensor instead of a concatenated vector, a Fourier encoding of the sensor position {in absolute meters}, not relative to the array, cross-sensor attention, and an attention pooling that returns a summary which is permutation-invariant and of a dimension independent of the number of sensors. The decoder is unchanged.}
\label{fig:arch}
\end{figure}
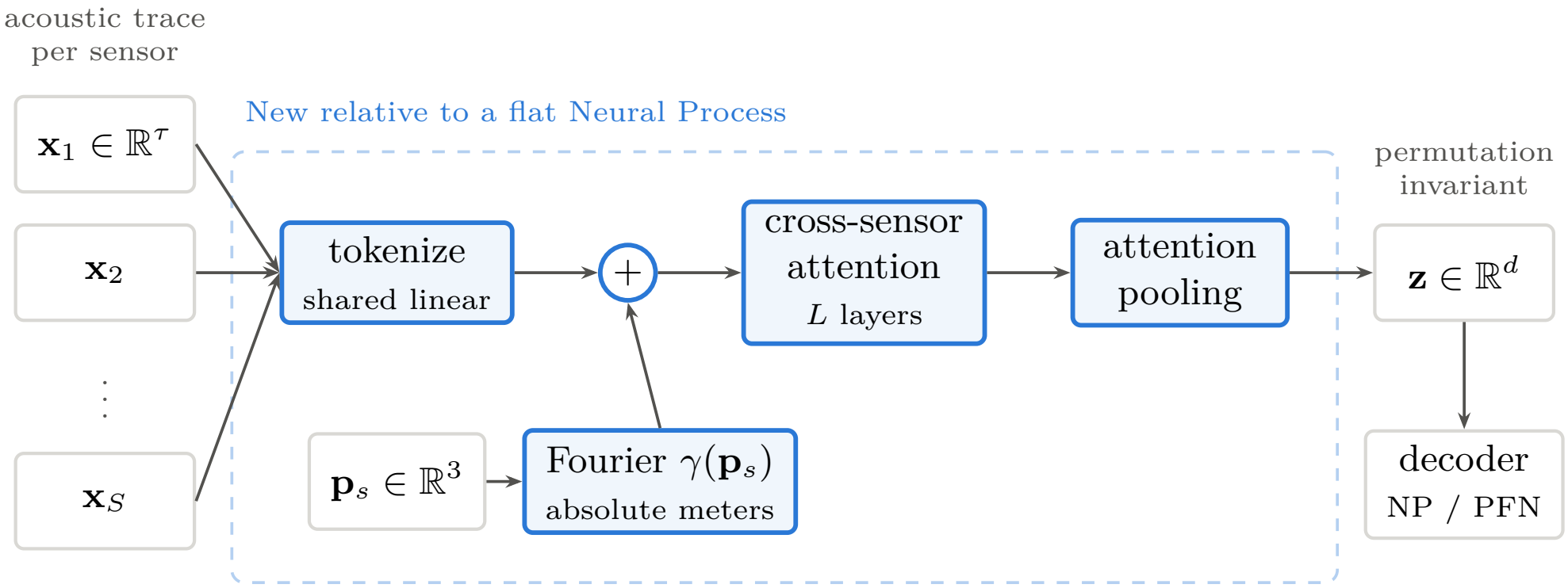

A contribution of this work is the spatial front end of Fig. \ref{fig:arch}. Instead of concatenating the acoustic traces of the $S$ hydrophones into a single vector, which ties the model to a fixed number and ordering of sensors, it makes four additions. First, each trace is embedded as its own token through one shared projection, so the model learns a single way of reading a hydrophone that applies to any sensor of any array, and every sensor of every training point trains the same weights. Second, a Fourier feature encoding \citep{tancik2020fourier} of the sensor’s absolute position (in meters) is added to its token. It tells the model where each trace was recorded, without which the array would be an unordered bag of measurements, and the Fourier features make small differences in position distinguishable to a network that otherwise favors smooth functions of its inputs. Third, the tokens attend to one another \citep{vaswani2017attention}, so that each is updated in light of all the others: the information about the source lies in how the measurements differ across the array, in their relative levels and multipath structure, more than in any single one of them. Fourth, an attention pooling \citep{lee2019settransformer} summarizes the tokens with learned weights, so that sensors can contribute unequally, into a vector that is permutation-invariant \citep{zaheer2017deepsets} and of size independent of $S$, which leaves the decoder unchanged. Of these four additions, the ablation of \ref{anx:firststage} finds the first three essential.

Each token concatenates a sensor’s acoustic slice with its Fourier position features, but their scales differ by roughly two orders of magnitude (standard deviations of about $5\times10^{-3}$ versus $0.7$), so the position features dominate, and the model collapses to predicting a constant. We rescale the acoustics by a single global standard deviation estimated once on the training set. Unlike per-sensor LayerNorm \citep{ba2016layernorm}, this preserves the cross-sensor amplitude ratios.

\subsection{The Two Context Regimes}
\label{sec:regimes}
During this work, we supply context to the neural models in two ways. In the \textbf{prefix} regime, the context is the opening of the transit itself, and the targets are its future complement. In the \textbf{calibration} regime, the context comes from a different transit of the same deployment, another trajectory, never the target's own path. The recurrent models are trained in the prefix regime, and the PFN and the S-AttnCNP in both.

\subsection{Models Compared}
\label{sec:names}

The models compared in this work differ along three axes (Table \ref{tab:names}). The \emph{front end} is either flat, with the $S$ acoustic traces concatenated into one vector, or the spatial front end of Section \ref{sec:spatial}, marked by the prefix S-. The \emph{context encoder} is attentive (Attn), recurrent (Rec), or the single transformer of the PFN. The \emph{latent path} is absent in a deterministic, conditional model, marked C as in \citet{garnelo2018cnp}, and present in a model marked L, which adds a global latent variable as in \citet{garnelo2018np}.

\begin{table}[tbp]
\scriptsize
\centering
\caption{Model names.}
{\scriptsize\setlength{\tabcolsep}{5pt}
\begin{tabular}{llll}
\toprule
Name & Front end & Context encoder & Latent path \\
\midrule
AttnCNP & flat & attention & --- \\
AttnLNP & flat & attention & yes \\
RecCNP & flat & recurrent & --- \\
RecLNP & flat & recurrent & yes \\
\addlinespace
S-AttnCNP & spatial & attention & --- \\
S-AttnLNP & spatial & attention & yes \\
S-RecCNP & spatial & recurrent & --- \\
S-RecLNP & spatial & recurrent & yes \\
\addlinespace
PFN & spatial & one transformer over context and targets & --- \\
\bottomrule
\end{tabular}}
\label{tab:names}
\end{table}

Our AttnCNP is not the same mean-pooled CNP of \citet{garnelo2018cnp}: its encoder already carries self-attention over the context and cross-attention from targets to context, the mechanism \citet{kim2019anp} introduced to address the CNP's underfitting. An AttnCNP and an AttnLNP therefore differ only in the latent path. The spatial front end, likewise, is one module with one configuration, shared by every S- model and by the PFN, so differences among those models come from what lies behind it.

\section{Control Protocol and Benchmark Design}
\label{sec:validation}
The protocol asks two questions of a trained localizer that its error cannot answer: whether it uses the acoustic signal at all, and whether part of its accuracy comes instead from the structure of the benchmark, the course or the repetition of the source trajectories. It answers them with controls on the input of the trained model (Section \ref{sec:val-input}), with a control on the data it is trained on (Section \ref{sec:val-data}), and with benchmarks built so that trajectories cannot be recognized (Section \ref{sec:val-bench}). On every dataset, the controls are reported next to the MAE, so that each error comes with evidence of what produced it.

\subsection{Input-Side Controls}
\label{sec:val-input}
The input-side controls perturb one input of the trained model at evaluation time and divide the MAE obtained by the intact MAE, on the same transits and with the same context. \emph{Noise} replaces the acoustic features of the target points by Gaussian noise of the same overall standard deviation, and \emph{zero} sets them to zero, while the context, its acoustics and its positions, is left intact. \emph{Order} feeds the points of the transit to the model in a random order, the context and the targets remaining the same points. A ratio of $1.0$ means that modifying that input changes nothing; therefore, the model was not using it. A model that localizes from the acoustics should lose most of its accuracy under \emph{noise} and \emph{zero}, whereas a model that predicts from the course of the track should be indifferent to them and sensitive to \emph{order} instead. In a model that encodes its context as a set, the acoustics are the only input that tells one target from another, so any such model that beats a constant prediction has a noise ratio above one, and because noise lies outside the training distribution, the corrupted error can exceed even that of a constant prediction. The control is therefore read as a test against one: a ratio near one shows an unused input, and a ratio above one a used input, whatever its size.

\subsection{Data-Side Control}
\label{sec:val-data}
The input-side controls invite the objection that they measure robustness to an out-of-distribution perturbation rather than the use of the signal: without retraining, a drop in performance after an input is removed may reflect the shift in distribution, not the loss of information \citep{hooker2019roar}. The data-side control, therefore, does not touch evaluation at all. It withdraws a shortcut from \emph{training}, retrains the same models with everything else held fixed, and evaluates both arms in the same way. A model that localizes from the acoustics should score the same in both arms; one that relied on the shortcut should get worse in the arm without it, and its input-side ratios then show whether it switches to the acoustics or simply loses accuracy. The shortcut withdrawn here is the repetition of the source trajectories across deployments (Section \ref{sec:ab}), and the control costs one retraining run per model.

\subsection{Benchmark Preconditions and Reporting by Region}
\label{sec:val-bench}
The controls detect a shortcut; a benchmark can also avoid offering one. These properties of how deployments are drawn are prerequisites for reading the results:
\begin{enumerate}
\item \textbf{Distinct trajectories per deployment.} If several deployments share the same set of trajectories, a model can memorize a finite set of paths and skip the acoustics entirely.
\item \textbf{One factor varying at a time.} If a held-out deployment differs in both geometry and environment, the two axes cannot be separated. In B2 (Section \ref{sec:benchmarks}), this forces the array to be \emph{pinned}, and pinning it requires fixed positions.
\item \textbf{No deployment in two splits.} A deployment shared between training and evaluation would be a form of train-test leakage \citep{kapoor2023leakage}.
\end{enumerate}
Finally, a mean over the held-out deployments assumes that they are homogeneous, and the failure of that assumption has been documented as hidden stratification \citep{oakdenrayner2020hidden}. Every error is therefore also reported by region of the held-out set: by the position of the array relative to the training arrays in the development set and in B1, and by water depth in B2.

\section{Experimental Setup}
\label{sec:setup}

\subsection{Development Set and Benchmarks}
\label{sec:benchmarks}

We use three simulated datasets, a development set and two benchmarks, B1 and B2. All pose the same task, locating a moving acoustic source with a ten-hydrophone array, and each is a collection of deployments in the sense of Section \ref{sec:method}, split by deployment into training, validation and test sets. The development set is where the spatial front end was designed and ablated and where the controls of Section \ref{sec:validation} are first applied: one of its two variants leaves a trajectory shortcut open on purpose, so that the controls have a shortcut to detect. Each benchmark closes that shortcut and holds out one factor of the problem from training, the array layout in B1 and the propagation environment in B2, so that its held-out score measures generalization along that factor alone. On every dataset, the models are trained from scratch on the training deployments, the validation deployments select the checkpoint, and the scores are computed on the held-out deployments (Section \ref{sec:protocol}).

The \textbf{Development set} contains two hundred deployments with $400$ trajectories each. This is where the spatial front end is built and ablated (\ref{anx:firststage}). It has two variants, built with the same layout seeds and the same split, that differ in whether the source trajectories are shared between deployments. In the \textsc{shared} variant, all deployments reuse the same $400$ trajectories, so a model can learn the paths themselves instead of using the acoustic information; we use it on purpose to expose that behavior. In the \textsc{distinct} variant, each deployment has its own trajectories, so that no path can be recognized.

In the development set and in B1, the held-out deployments are chosen by where their arrays sit. The deployments are ranked by the distance of their array centroid from the center of all centroids. The most central and the most peripheral are held out, the half of each group farther from the training arrays for validation and the other half for testing, while those in between are used for training. Each held-out deployment is then labeled against the convex hull of the training centroids: the central ones fall inside it (\emph{interp}), the peripheral ones outside (\emph{extrap}). Reporting them separately distinguishes a model that can place an array in a region the training arrays surround from one that can place an array where none has been. The development set holds out $40$ of its $200$ deployments, $20$ of each kind, and B1 holds out $2000$ of its $10\,000$.

\textbf{B1: unseen deployments}. Ten thousand deployments, each with its own array layout and its own trajectories; i.e., we fix the acoustic channel and change the location of the hydrophones. The held-out deployments place arrays that the model has never seen, and the benchmark measures whether a model can localize with a new array in a known medium. B1 spends its size on layouts, with three trajectories in each of ten thousand deployments, so that what a model learns is how the array geometry maps to the source position.

\textbf{B2: unseen environments}. Four thousand deployments in which the array is pinned to one layout and the propagation environment is drawn anew for each, its five parameters independently and uniformly: water depth $30$-$120$ m, sound speed in the water $1470$-$1540$ m/s, sound speed in the bottom $0.70$-$0.95$ times that of the water, spreading exponent $1.4$-$2.0$, and hydrophone height above the bottom $1$-$5$ m, with the source at the surface. The held-out deployments are new environments, and the benchmark measures whether a model can localize in a medium it has never encountered, with a known array.

\begin{figure}[tbp]
\centering
\begin{subfigure}[b]{0.670\linewidth}\centering
\includegraphics[width=\linewidth]{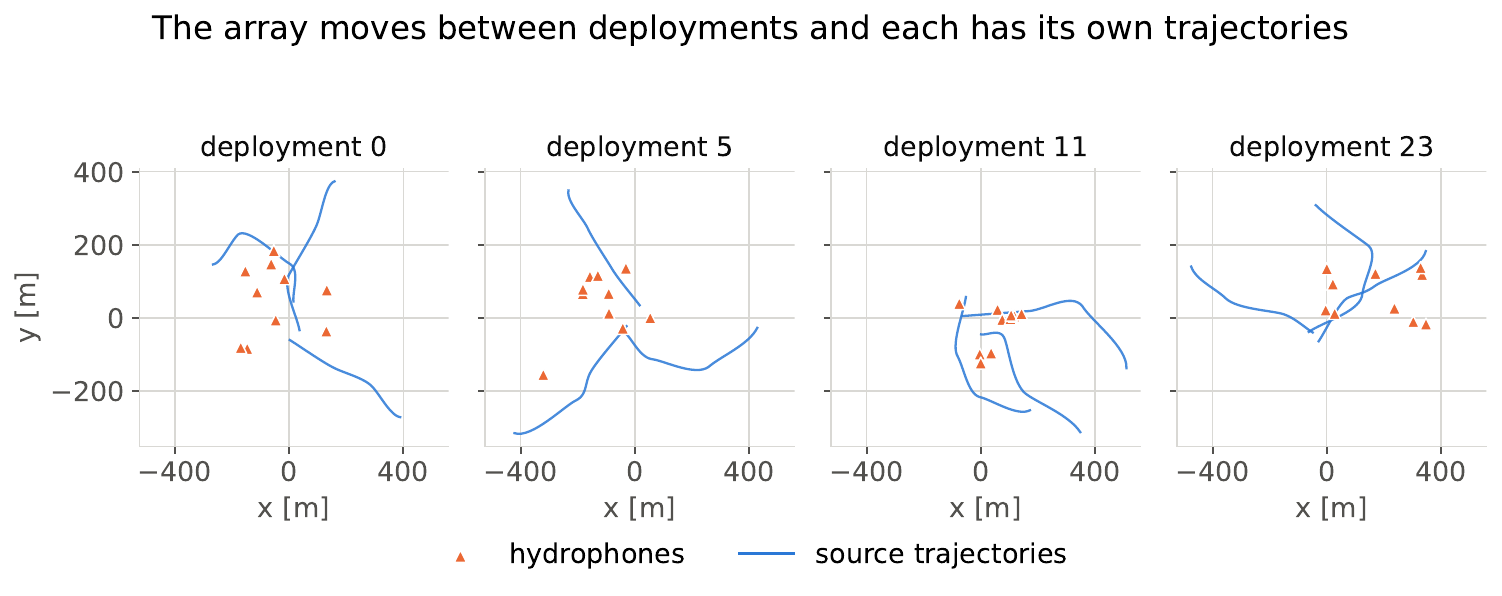}
\caption{Four deployments.}\end{subfigure}\hfill
\begin{subfigure}[b]{0.325\linewidth}\centering
\includegraphics[width=\linewidth]{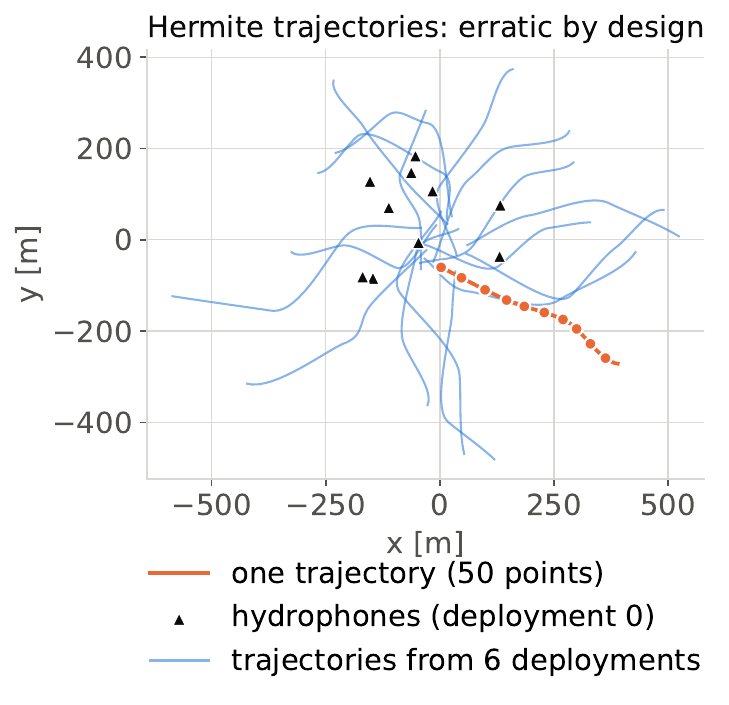}
\caption{Source trajectories.}\end{subfigure}
\caption{The task. (a) Four deployments drawn from one of the datasets, on shared axes: both the array geometry and the source trajectories change from one deployment to the next, so a model that memorized either would not transfer. (b) Trajectories are cubic Hermite splines through random waypoints. One is highlighted with its $50$ sampled points, with the hydrophones of one deployment for scale.}
\label{fig:task}
\end{figure}

B1 and B2 satisfy the three preconditions of Section \ref{sec:val-bench}; the \textsc{shared} development set violates the first on purpose. Fig. \ref{fig:task} shows what a deployment looks like and the source trajectories that cross it.

All the \textbf{data} is summarized in Table \ref{tab:families}, and all of it is generated with the statistical channel model of \citet{qarabaqi2013channel}: the deterministic multipath of surface and bottom reflections \citep[ch.~1]{jensen2011coa}, with spreading and absorption loss along each path \citep{stojanovic2009channel}, on which random large-scale drifts of the propagation geometry and small-scale scattering are superimposed. All three share one acoustic model: a sampled frequency response propagates through this channel, computed over $10$-$20$ kHz at $50$ Hz resolution, and each sensor records $201$ samples of the received signal at a signal-to-noise ratio of $10$ dB. Each sensor's record is referenced to its own direct arrival, so the features maintain the amplitude and multipath structure at each sensor but not the differences in arrival times between sensors.

\begin{table}[tbp]
\centering \caption{The data families. Features are per sample, $\tau \times S$ with $S=10$ sensors throughout.}
{\scriptsize\setlength{\tabcolsep}{3.5pt}\setlength{\tabcolsep}{3pt}%
\begin{tabular}{llrrrrl}
\toprule
Family & Used for & \multicolumn{1}{c}{Deploy.} & \multicolumn{1}{c}{Traj./d.}
& \multicolumn{1}{c}{$\theta$} & \multicolumn{1}{c}{Feat.} & Held out \\
\midrule
\texttt{random\_task} \textsc{shared}   & development: controls, ablation &    200 & 400 & 2 & 2010 & layout \\
\texttt{random\_task} \textsc{distinct} & development: A/B second arm &    200 & 400 & 2 & 2010 & layout \\
\addlinespace
\texttt{pfn10kd}    & B1 &  10\,000 &   3 & 2 & 2010 & layout, at scale \\
\texttt{pathD}      & B2 &   4\,000 &   6 & 1 & 2010 & environment (pinned array) \\
\bottomrule
\end{tabular}
}
\label{tab:families}
\end{table}

\subsection{Evaluation Protocol}
\label{sec:protocol}
Unless stated otherwise, every model is evaluated in the same way. For each held-out deployment, we draw six transits. The context is the first $10$ of the $50$ points of a transit, and the targets are the remaining $40$. The reported figure is the mean localization error in meters over the held-out deployments, overall and within each region of Section \ref{sec:val-bench}; we call it the region MAE. The scores pool the validation and test halves, which together span the full range of array displacement. Scoring the test half alone changes no error in Table \ref{tab:b2} by more than $0.3$ m. Each dataset is trained separately, with the same recipe: the models of Table \ref{tab:b1} are trained on B1 and those of Table \ref{tab:b2} on B2. The draw of transits is repeated for three evaluation seeds on each of three training seeds. In the development set, each draw takes different transits, and the means and standard deviations are calculated over the $n = 9$ evaluations. In B1 and B2, every draw takes the same transits, so the replicates are the three training seeds, and the standard deviation is taken over them.

\section{Experimental Results}
\label{sec:results}

We first apply the controls of Section \ref{sec:validation} to the development set, where the \textsc{shared} variant leaves a trajectory shortcut open on purpose, to establish which models localize from the acoustics and which take shortcuts (Section \ref{sec:controls}). The two benchmarks then hold out one factor each, the array layout in B1 (Section \ref{sec:b1}) and the propagation environment in B2 (Section \ref{sec:b2}), and on both the input-side controls are reported alongside the error.

\subsection{Controls on the Development Set}
\label{sec:controls}

\subsubsection{On the Input Side}
\label{sec:controls-input}

To demonstrate our thesis, namely that a good MAE need not reflect learning from acoustics, we apply the three input-side controls of Section \ref{sec:val-input} to every model trained on the \textsc{shared} variant.

\begin{table}[tbp]
\centering \caption{Shortcut diagnostics on the \textsc{shared} variant of the development set. MAE in meters, lower values are better. \emph{Noise}, \emph{zero} and \emph{order} divide the MAE obtained with that input perturbed by the original MAE: a ratio near $1$ means that the model does not use that input. MAE as mean $\pm$ sd over three evaluation seeds. S-AttnCNP and RecCNP reach a similar MAE by opposite means, the first relying on the acoustics and the second on the temporal order of its context. With the spatial front end, the recurrent model uses both and reaches the lowest error. Model names as in Table \ref{tab:names}.}
{\scriptsize\setlength{\tabcolsep}{4.5pt}\begin{tabular}{lrrrr}
\toprule
Model & \multicolumn{1}{c}{MAE [m]} & \multicolumn{1}{c}{noise} & \multicolumn{1}{c}{zero} & \multicolumn{1}{c}{order} \\
\midrule
S-AttnCNP & 20.99 $\pm$ 0.43 & 23.60 & 22.30 & 1.00 \\
RecCNP & 23.25 $\pm$ 1.61 & 1.01 & 1.01 & 10.41 \\
S-RecCNP & 13.98 $\pm$ 1.19 & 23.31 & 28.91 & 9.93 \\
S-AttnLNP & 50.47 $\pm$ 4.05 & 8.15 & 8.76 & 1.00 \\
S-RecLNP & 43.93 $\pm$ 0.65 & 4.73 & 6.13 & 3.93 \\
RecLNP & 83.70 $\pm$ 5.96 & 1.00 & 1.00 & 2.88 \\
AttnCNP & 79.83 $\pm$ 5.39 & 1.86 & 1.90 & 1.00 \\
AttnLNP & 138.37 $\pm$ 5.03 & 1.86 & 1.89 & 1.00 \\
\bottomrule
\end{tabular}
}
\label{tab:diagnostics}
\end{table}

\begin{figure}[tbp]
\centering
\includegraphics[width=0.5\linewidth]{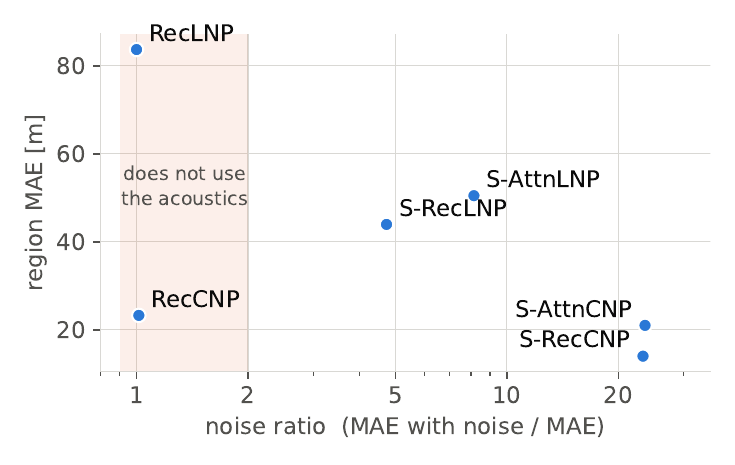}
\caption{Error against the noise ratio, \textsc{shared} development set. Lower error is better. The shaded band is where replacing the acoustics with noise leaves the error practically unchanged, that is, where a model does not use them. S-AttnCNP and RecCNP have comparable MAE and fall at opposite extremes; both recurrent models without the spatial front end are inside the band, and the S-RecCNP, the RecCNP with the front end, is the most accurate model and lies far outside it.}
\label{fig:shortcut}
\end{figure}

Table \ref{tab:diagnostics} gives the main numbers of this control test, and Fig. \ref{fig:shortcut} plots error against the noise ratio, which is where the structure is easiest to see: the models separate into a cluster that collapses without the acoustics and a cluster that does not notice their absence. 

The latent models in that table sit well behind the deterministic ones: S-AttnLNP, S-RecLNP and RecLNP have between two and four times the error of S-AttnCNP, S-RecCNP and RecCNP. Each pair differs only in the latent path (Section \ref{sec:names}), so this is an effect of the latent variable, and \ref{anx:latent} measures this effect.

The pair that matters most in Table \ref{tab:diagnostics} is S-AttnCNP and RecCNP, which differ by $11\%$ in MAE, little more than two meters, and are mirror images of one another. The first degrades by a factor of $24$ when it loses the acoustics and is indifferent to temporal order, as befits a permutation-invariant encoder. The second is indifferent to the acoustics and is multiplied by ten when its order is broken. The two models reach nearly the same MAE by opposite mechanisms, so the MAE alone does not show that a model uses its acoustic features.

\subsubsection{On the Data Side: The Trajectory-Mode A/B}
\label{sec:ab}

The data-side control of Section \ref{sec:val-data} answers the objection that the input-side ratios measure robustness to an out-of-distribution input rather than the use of the signal. It trains the same three models, the S-AttnCNP, the RecCNP and the S-RecCNP, on each variant of the development set with the same recipe, and evaluates them in the same way. The two variants have the same number of deployments and of trajectories per deployment, layouts drawn from the same seeds, and the same frozen split into $160$ training and $40$ held-out deployments. They differ in where the trajectories come from. In the \textsc{shared} variant, all deployments reuse one common set of $400$ trajectories, so the paths of a held-out deployment have already been seen in training, recorded by other arrays, and a model can recognize the path without listening. In the \textsc{distinct} variant, each deployment has its own $400$ trajectories, so the paths of a held-out deployment are new and cannot be recognized, and a model that does not use the acoustics can only extrapolate the track from its context. A model that localizes from the acoustics should score the same in both arms; one that relies on the paths should get worse in the second.

\begin{table}[tbp]
\centering \caption{Effect of giving each deployment its own trajectories. MAE in meters, lower values are better; \emph{noise} and \emph{order} as in Table \ref{tab:diagnostics}; \emph{interp} and \emph{extrap} are the held-out deployments whose array centroid lies inside and outside the convex hull of the training centroids (Section \ref{sec:benchmarks}). Three training and evaluation seeds per cell. With its own trajectories per deployment, the RecCNP more than doubles its error and still ignores the acoustics (noise ratio near $1$), while the S-AttnCNP and the S-RecCNP are unchanged within seed noise; only the order column separates the last two.}
{\scriptsize\setlength{\tabcolsep}{4.5pt}\begin{tabular}{llrrrrr}
\toprule
Model & Trajectories & \multicolumn{1}{c}{MAE [m]} & \multicolumn{1}{c}{interp.} & \multicolumn{1}{c}{extrap.} & \multicolumn{1}{c}{noise} & \multicolumn{1}{c}{order} \\
\midrule
S-AttnCNP & shared & 20.99 $\pm$ 0.43 & 18.56 & 23.41 & 23.60 & 1.00 \\
 & own & 20.31 $\pm$ 0.68 & 18.82 & 21.81 & 22.82 & 1.00 \\
\addlinespace
RecCNP & shared & 23.25 $\pm$ 1.61 & 23.15 & 23.36 & 1.01 & 10.41 \\
 & own & 53.90 $\pm$ 3.89 & 55.41 & 52.39 & 1.06 & 4.57 \\
\addlinespace
S-RecCNP & shared & 13.98 $\pm$ 1.19 & 12.26 & 15.71 & 23.31 & 9.93 \\
 & own & 14.02 $\pm$ 1.61 & 12.87 & 15.18 & 23.58 & 9.75 \\
\bottomrule
\end{tabular}
}
\label{tab:ab}
\end{table}

The result is asymmetric (Table \ref{tab:ab}): both spatial models are unchanged within seed noise, and the flat recurrent one doubles its error. But the decisive number is the noise column. Deprived of a finite set of paths, the RecCNP does not switch to using the acoustics: its error rises and its noise ratio stays near one, since without the shared paths, what it has left is the course of the track. The S-RecCNP shows why the protocol needs all three controls. It uses the acoustics in both arms, and withdrawing the repeated paths leaves its error unchanged, so neither the noise control nor the data-side control finds a shortcut. Only the order control does: in both arms, breaking the order of its context multiplies its error by about ten, so part of its accuracy comes from the course of the track.

\subsubsection{Recurrent Models With the Spatial Front End}
\label{sec:qualification}

It would be wrong to read the A/B as saying that recurrent models cannot use the acoustics. Withdrawing the shortcut alone does not make the flat recurrent model use them (Section \ref{sec:ab}); the spatial front end does. Trained on the same data, the RecCNP and the S-RecCNP differ only in the front end, and the front end turns a model that ignores the acoustics into one that uses them, with a $40\%$ lower error, the lowest on the development set (Table \ref{tab:diagnostics}). The latent pair, RecLNP and S-RecLNP, shows the same change. What the front end supplies is what the flat input lacks: the position of each sensor and a representation in which every sensor is read the same way.

A recurrent model without the spatial front end, therefore, takes the trajectory shortcut when the benchmark offers one and does not turn to the acoustics when it is withdrawn. With the front end, it uses the acoustics and maintains its dependence on the order of its context, which the benchmarks examine next.

\subsection{B1: Unseen Deployments}
\label{sec:b1}

\begin{figure}[tbp]
\centering
\includegraphics[width=0.7\linewidth]{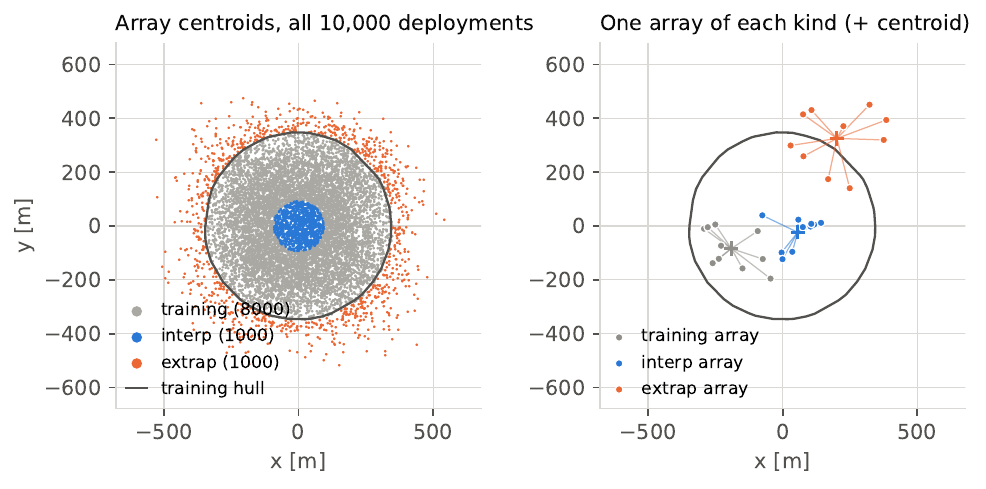}
\caption{Interpolation and extrapolation in B1. Left: the array centroids of all $10\,000$ deployments. Training deployments form a ring; the held-out \emph{interp} deployments fill the disk it encloses and the \emph{extrap} deployments lie outside the convex hull of the training centroids (dark outline). Right: one array of each kind at the median distance of its group, each sensor joined to its array's centroid ($+$). No interp array has a sensor outside the training hull, while the typical extrap array has $70\%$ of its sensors outside it.}
\label{fig:regions}
\end{figure}

B1 is split by geometry as described in Section \ref{sec:benchmarks} (Fig. \ref{fig:regions}). The $1000$ most central and the $1000$ most peripheral of its $10\,000$ deployments are held out, and the $8000$ in between, a ring from $92$ to $349$ m from the center, are used for training. Each deployment contains three simulated trajectories.

\begin{table}[tbp]
\centering \caption{B1. Region MAE [m] for models trained in each context regime, all evaluated with a prefix context (Section \ref{sec:protocol}). Lower values are better. The \emph{noise} and \emph{order} columns, defined as in Table \ref{tab:diagnostics}, are from the prefix-trained models; mean $\pm$ sd over three training seeds. Every spatial model uses the acoustics, and only the recurrent ones depend on the order of their context; in the prefix regime, the PFN and the S-RecCNP are within seed noise in MAE, and only the order column separates them.}
{\scriptsize\setlength{\tabcolsep}{4.5pt}\begin{tabular}{lrrrrrrrr}
\toprule
Model & \multicolumn{1}{c}{prefix} & \multicolumn{1}{c}{interp} & \multicolumn{1}{c}{extrap} & \multicolumn{1}{c}{calib.} & \multicolumn{1}{c}{interp} & \multicolumn{1}{c}{extrap} & \multicolumn{1}{c}{noise} & \multicolumn{1}{c}{order} \\
\midrule
PFN & 22.66 $\pm$ 0.64 & 19.73 & 25.59 & 19.63 $\pm$ 0.46 & 17.10 & 22.16 & 15.36 & 1.00 \\
S-RecCNP & 24.29 $\pm$ 2.28 & 21.63 & 26.95 & -- & -- & -- & 11.96 & 6.43 \\
S-AttnCNP & 29.17 $\pm$ 0.60 & 25.05 & 33.29 & 28.47 $\pm$ 0.91 & 26.89 & 30.06 & 11.64 & 1.00 \\
S-RecLNP & 64.72 $\pm$ 4.60 & 60.06 & 69.39 & -- & -- & -- & 1.97 & 3.00 \\
\bottomrule
\end{tabular}
}
\label{tab:b1}
\end{table}

On B1, the controls agree with the development set: every spatial model uses the acoustics, and what still separates them is the order of the context. The S-RecCNP, the RecCNP of Section \ref{sec:controls} with the spatial front end, uses the acoustics: replacing them by noise multiplies its error by an order of magnitude (Table \ref{tab:b1}). As on the development set, it also depends on temporal order: its error rises more than sixfold ($+543\%$) when the order of its context is broken, whereas the PFN's does not move. The PFN's insensitivity is guaranteed by design, since it encodes the context as a set, and serves only as a check of the implementation; the informative number is the recurrent model's, which shows that part of its accuracy comes from the course of the track, not from the acoustics. That difference is what separates the two models.

In MAE, that distinction is not visible. In the prefix regime, the gap between the PFN and the S-RecCNP is within the S-RecCNP's spread across seeds, so B1 does not separate them by error alone; training in the calibration regime improves the PFN by $3$ m but leaves the S-AttnCNP within seed noise.

The PFN's lead over the S-AttnCNP, a $31\%$ lower error in the calibration regime, measures the joint readout of Section \ref{sec:method}. The two share the same spatial front end, the data, the split and the training recipe, and both backbones are built from complete transformer blocks. What differs is that the PFN processes context and targets as one sequence under TabPFN's mask, six blocks deep, where the S-AttnCNP encodes and decodes in separate modules. Capacity does not explain the gap: the PFN's backbone is only $9\%$ larger ($1.22$ M against $1.12$ M parameters).

\ref{anx:curves} reports four further diagnostics on B1: the error as hydrophones are removed from the array, as the context holds fewer position fixes, as the array lies farther from the training arrays, and as the target lies farther along the transit from the context.

\subsection{B2: Unseen Environments}
\label{sec:b2}

B2 isolates the environment: the array is {pinned} across all sets and what varies is the medium, with the five parameters of the channel model drawn as described in Section \ref{sec:benchmarks} \citep{stojanovic2009channel,qarabaqi2013channel}; the two sound speeds set the reflection coefficient of the bottom \citep[ch.~1]{jensen2011coa}.

\begin{table}[tbp]
\centering \caption{B2. Region MAE [m] for models trained in each context regime, all evaluated with a prefix context; columns and seeds as in Table \ref{tab:b1}. Lower values are better. Held-out geometries are labeled \emph{shallow}/\emph{deep} instead of interp/extrap: with the array pinned, the meaningful axis is depth, not displacement from the training hull. As in B1, every model uses the acoustics and only the S-RecCNP depends on the order of its context. In the prefix regime, the PFN and the S-RecCNP tie overall but not by depth, the PFN being better in shallow water and worse in deep water, a difference that the pooled error hides.}
{\scriptsize\setlength{\tabcolsep}{4.5pt}\begin{tabular}{lrrrrrrrr}
\toprule
Model & \multicolumn{1}{c}{prefix} & \multicolumn{1}{c}{shallow} & \multicolumn{1}{c}{deep} & \multicolumn{1}{c}{calib.} & \multicolumn{1}{c}{shallow} & \multicolumn{1}{c}{deep} & \multicolumn{1}{c}{noise} & \multicolumn{1}{c}{order} \\
\midrule
PFN & 25.55 $\pm$ 0.17 & 20.58 & 30.26 & 20.06 $\pm$ 0.82 & 17.39 & 22.59 & 15.84 & 1.00 \\
S-RecCNP & 25.04 $\pm$ 1.42 & 23.46 & 26.52 & -- & -- & -- & 9.01 & 6.24 \\
S-AttnCNP & 31.89 $\pm$ 0.90 & 25.90 & 37.56 & 25.89 $\pm$ 0.71 & 22.91 & 28.70 & 11.27 & 1.00 \\
\bottomrule
\end{tabular}
}
\label{tab:b2}
\end{table}

\begin{figure}[tbp]
\centering
\includegraphics[width=0.7\linewidth]{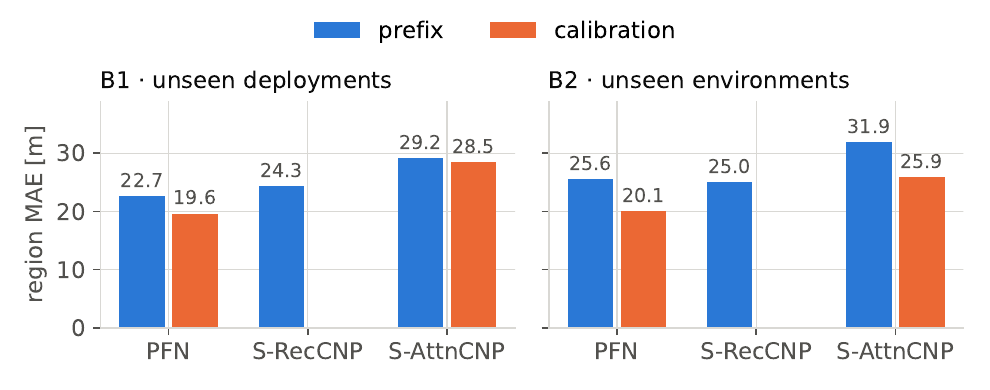}
\caption{B1 and B2 for models trained in each context regime, all evaluated with a prefix context. Region MAE in meters, lower values are better. Calibration-regime training gives the lowest error on both benchmarks, and it helps more on B2 than on B1.}
\label{fig:benchmarks}
\end{figure}

Fig. \ref{fig:benchmarks} places B2 beside B1 for both training regimes. Calibration-regime training helps more on B2 than on B1, improving both the PFN and the S-AttnCNP by $5$ to $6$ m, against $3$ m and a change within seed noise on B1, and it leaves the PFN with a $23\%$ lower error than the S-AttnCNP on B2.

As in B1, the S-RecCNP depends on temporal order and the PFN does not (Table \ref{tab:b2}). The overall column hides a crossover. Under the prefix regime, the PFN and the S-RecCNP are about half a meter apart overall, but they are not matched in the same water: the PFN is clearly better in shallow water and clearly {worse} in deep water. Every model degrades with depth, but by different factors, $1.47\times$ for the PFN and $1.13\times$ for the S-RecCNP, and training in the calibration regime narrows the PFN's own depth penalty to $1.30\times$.

To see where the deep water penalty comes from, we retrain every model on the shallow and on the deep half of the training deployments (\ref{sec:depth}). Trained only on its own band, every architecture finds deep water about $1.25\times$ harder, so the penalty is shared, not specific to the PFN. What differs is how much each model gains from the other band: the deep water deployments help the PFN most in shallow water, the shallow water ones help the S-RecCNP most in deep water, and that asymmetry is what produces the crossover above.

\section{Discussion}
\label{sec:discussion}

We have seen that any learned localization system evaluated on a simulated benchmark inherits the same risk: the generator that makes the task tractable also makes shortcuts available \citep{geirhos2020shortcut}, and the headline metric may be blind to which one the model used \citep{lapuschkin2019cleverhans}. The protocol of Section \ref{sec:validation} is cheap, two input ablations that reuse the trained checkpoint and one data-side A/B that costs a retraining run, and it is the difference between reporting a number and reporting a mechanism. Its controls are complementary: the most accurate model on the development set, the S-RecCNP, passes both the acoustic and the data-side control, and only the order control shows that part of its accuracy comes from the course of the track.

A narrower version of the same lesson recurs with aggregates. Two findings in this work were invisible until a pooled number was split: the shallow/deep crossover of Section \ref{sec:b2}, and the depth-stratified result of \ref{sec:depth}, where the specialists' pooled scores suggest total failure while the per-region split shows the deep-only PFN close to the full model in deep water. This is why the protocol reports every error by region (Section \ref{sec:val-bench}).

With that in mind, the PFN is superior on mechanism, not on MAE. In both B1 and B2, its gap to the S-RecCNP is within the S-RecCNP's spread across seeds. What separates them is the dependence on temporal order (Sections \ref{sec:b1} and \ref{sec:b2}): the PFN cannot use the order of its context, while the recurrent model also leans on where the track has been. We expect that dependence not to carry over to a source whose motion departs from those trajectories, and the drift curves of \ref{anx:curves}, where the recurrent models lead only on the targets nearest the context, point the same way. The advantage is not uniform, however. In the deep half of the B2 environment prior, the recurrent model is the better one, and the shallow water deployments help it there more than they help the PFN (\ref{sec:depth}).

The protocol has a defined scope. A noise ratio above one shows that a model uses the acoustic signal, not which part of it: in our data, each sensor's record is referenced to its own direct arrival, so the differences in arrival time between sensors are absent, and whatever a model that relies on the acoustics uses is the amplitude and multipath structure at each sensor, not the arrival-time differences on which classical triangulation rests. The controls target the two shortcuts a trajectory generator opens, the repetition and the course of the trajectories, and a generator with further degrees of freedom calls for controls of the same kind. Finally, all the data is simulated, with a range-independent channel, which makes measured data the protocol's natural next test.

\section{Conclusion}
\label{sec:conclusion}

This work set out to show that a competitive MAE does not, on its own, demonstrate localization in sensor-agnostic underwater acoustic localization, and on a benchmark that offers a shortcut, it does not: a recurrent model without the spatial front end matches the error of a spatial model while ignoring the acoustics. The spatial front end frees these models from a fixed number and order of hydrophones, and on the same data it turns a recurrent model that ignores the acoustics into one that uses them; a PFN built on it generalizes to unseen deployments and environments while using them, with predictions that, by design, do not depend on the order of the context.

The broader lesson concerns validation. A localizer learned from a simulator should be validated with more than an error metric, because the shortcuts that a simulator opens do not show in an aggregate error. Here, they were exposed only by perturbing the inputs of the trained model, by retraining with the shortcut withdrawn, by benchmarks that hold out one factor of the problem at a time, and by splitting pooled errors by region. None of these is expensive next to training the model, and together they tell what a model has learned, which its error alone does not. We recommend that such controls become part of the standard reporting for learned localizers, and the benchmarks of this work are built to support them.

Several lines of work follow. The first is applying the protocol to measured data, and to signal models that keep the differences in arrival time between sensors, such as a broadband probe with absolute timing, which make the array geometry observable from the acoustics. Second, sources whose motion departs from the training trajectories would test directly whether the recurrent models' dependence on the order of their context fails to transfer, as we expect. Third, localizing when the sensor positions are not given, by recovering the array geometry from a calibration pass, would extend the benchmarks to a factor that is not held out here. Finally, a training scheme that keeps the decoder from depending on information absent at test time may let the latent models compete with the deterministic ones.

\section*{CRediT authorship contribution statement}
\textbf{Fernando Fernández Salvador:} Conceptualization, Methodology, Software, Validation, Formal analysis, Investigation, Data curation, Visualization, Writing -- original draft, Writing -- review \& editing. \textbf{Philipp Dahlinger:} Conceptualization, Methodology, Formal analysis, Validation, Writing -- review \& editing. \textbf{Juan Parras:} Supervision, Writing -- review \& editing. \textbf{Gerhard Neumann:} Supervision, Writing -- review \& editing.

\section*{Declaration of competing interest}
The authors declare that they have no known competing financial interests or personal relationships that could have appeared to influence the work reported in this paper.

\section*{Acknowledgements}
This research was funded by the Spanish Ministry of Science, Innovation and Universities, the National Research Agency (10.13039/501100011033) and the European Regional Development Fund under the grant PID2023-146540OB-C42 (NEMO4EX).

\section*{Data availability}
The code used in this study, including the simulator that generates every dataset, the models, the training and evaluation scripts, and the training, validation and test splits, is openly available at \url{https://github.com/FernandoFS96/sensor-agnostic-localization}. 

\appendix

\section{First Stage: Spatial Neural Processes}
\label{anx:firststage}
This appendix documents where the main gains from introducing the spatial front end come from.

\begin{table}[h]
\centering \caption{Ablation of the spatial front end of the S-AttnCNP on the \textsc{shared} variant of the development set. Region MAE [m], $n = 9$; lower values are better. Removing per-sensor tokenization, the position encoding or cross-sensor attention multiplies the error several times over, while replacing attention pooling by a plain mean leaves it unchanged within seed noise.}
{\scriptsize\setlength{\tabcolsep}{4.5pt}\begin{tabular}{lrrrr}
\toprule
Variant & \multicolumn{1}{c}{MAE [m]} & \multicolumn{1}{c}{interp.} & \multicolumn{1}{c}{extrap.} & \multicolumn{1}{c}{$n$} \\
\midrule
full & 20.99 $\pm$ 0.43 & 18.56 & 23.41 & 9 \\
no tokenize & 107.83 $\pm$ 2.96 & 103.28 & 112.38 & 9 \\
no position & 170.08 $\pm$ 6.95 & 175.68 & 164.49 & 9 \\
no attention & 64.82 $\pm$ 1.01 & 63.29 & 66.35 & 9 \\
mean pool & 20.76 $\pm$ 0.67 & 18.28 & 23.23 & 9 \\
\bottomrule
\end{tabular}
}
\label{tab:ablation}
\end{table}

The ablation was run on the \textsc{shared} variant, where a variant that does not use the acoustics could still draw on the repeated paths. Only the \emph{no position} variant is in that situation: under noise, its error rises only from $170$ to $190$ m. Whatever the shared paths contribute can only lower its error, so the cost of removing the position encoding is, if anything, understated. The \emph{no tokenize} variant uses the acoustics (with noise, its error of $314$ m exceeds the $233$ m of predicting the centroid of the context for every target), and the full and \emph{mean pool} rows carry over unchanged, since the A/B shows the spatial model's error is the same in both variants to within seed noise.

Removing per-sensor tokenization multiplies the error by five, removing the absolute-position encoding by eight, and removing cross-sensor attention by three. Replacing attention pooling \citep{lee2019settransformer} with a plain mean \citep{zaheer2017deepsets}, by contrast, leaves the error unchanged within seed noise.

Under context placements that the models were not trained on, the plain mean performs better. Both variants are trained with the opening of the transit as context; however, with the context points scattered over the transit instead, mean pooling reaches $41.3$ m against the full model's $56.3$ m. With a single late fix, it reaches $30.4$ against $46.4$ m. We nevertheless keep attention pooling in every model, since the two tie on the contiguous context behind every reported result, prefix or calibration, and the models compared in each table share the same front end.

\section{Why the Latent Models Underperformed}
\label{anx:latent}

We saw that every latent model in this work underperforms its deterministic counterpart. Since the two share an encoder and differ only in the latent path (Section \ref{sec:names}), the question is what the latent costs are. As shown here, the answer is an inference gap.

Training uses posterior teacher forcing, that is, the decoder is handed $z \sim q(z \mid C \cup T)$, a latent inferred from the context {and the target labels}. At evaluation, only $p(z \mid C)$ exists, and the decoder receives its mean. If the KL term does not pull the two together, the decoder has learned to rely on information that is absent at test time. The deterministic pathway has no such exposure, it only ever sees the context. Table \ref{tab:latent} measures the size of that gap by running the same checkpoint both ways.

\begin{table}[tbp]
\centering
\caption{MAE [m] for the same checkpoints decoded from the prior latent (the reported setting) and from the posterior latent (the training setting). Same held-out pool, transits, context and seeds as Table \ref{tab:diagnostics} ($n = 9$), so the prior column equals the MAE there. The deterministic models carry no latent and are the control: their columns must and do coincide. Lower values are better. Decoded from the posterior, the S-AttnLNP is more accurate than the S-AttnCNP; decoded from the prior, both latent models lose almost a factor of three.}
{\scriptsize\setlength{\tabcolsep}{4.5pt}\begin{tabular}{lrrr}
\toprule
Model & \multicolumn{1}{c}{$z$ from the prior} & \multicolumn{1}{c}{$z$ from the posterior} & \multicolumn{1}{c}{ratio} \\
\midrule
S-AttnLNP & 50.47 $\pm$ 4.05 & 17.62 $\pm$ 0.56 & 2.86$\times$ \\
AttnLNP & 138.37 $\pm$ 5.03 & 47.57 $\pm$ 5.75 & 2.91$\times$ \\
\addlinespace
\multicolumn{4}{l}{\footnotesize\itshape no latent: the two columns must coincide} \\
S-AttnCNP & 20.99 $\pm$ 0.43 & 20.99 $\pm$ 0.43 & 1.00$\times$ \\
AttnCNP & 79.83 $\pm$ 5.39 & 79.83 $\pm$ 5.39 & 1.00$\times$ \\
\bottomrule
\end{tabular}
}
\label{tab:latent}
\end{table}

We can see that the decoder is not the problem since, given the latent it trained on, the S-AttnLNP is {more accurate} than the S-AttnCNP on the same trajectories and the same context. Given the latent it will actually receive, it is almost three times worse. The flat latent model, AttnLNP, loses the same factor, so the effect is a property of the latent path and not of the spatial front end.

Three candidate explanations are ruled out by the runs themselves. The latent has not collapsed: the KL settles near $0.05$-$0.09$ in normalized units, not at zero, so the posterior stays informative and the prior does not match it. Evaluation does not inject sampling noise: the decoder is given the distribution mean, not a draw. And model selection is not optimistic: validation during training already uses the prior path, so the checkpoints were chosen based on the metric used at test time.

What remains is the task itself. The context is roughly ten position fixes out of fifty points, and the targets reveal a great deal about where the trajectory goes that ten fixes do not determine. The posterior can encode that; the prior, which sees only the context, cannot. A latent variable is worth its cost when the context identifies the task, and here it does not identify it closely enough.
The consequence is that the deterministic models are the right default for this problem.

\section{Where the Deep Water Penalty Comes From}
\label{anx:depth}
\label{sec:depth}

We retrain the models on the shallow half of the training deployments and on the deep half, and evaluate every arm on the same untouched held-out pool (Table \ref{tab:depth}; the design is described at the end of this appendix). Two comparisons follow from it. The two specialists measure how much harder deep water is for each model, with neither band helped by the other. Each specialist against the full model, which sees the same deployments of that band plus those of the other, measures how much the other band helps.

\begin{table}[tbp]
\centering
\caption{B2 by training-set depth band, region MAE [m]. \emph{Specialist} is the deep-only model on deep water over the shallow-only model on shallow water: two specialists matched in training-set size to $1.6\%$, each measured on the band it was trained for. \emph{Full} is the same ratio for the model trained on everything. Lower values are better. The specialist ratio is nearly the same for the three models, while the full ratio is not.}
{\scriptsize\setlength{\tabcolsep}{4.5pt}\begin{tabular}{lrrrrrr}
\toprule
& \multicolumn{2}{c}{full (3200)} & \multicolumn{1}{c}{shallow-only} & \multicolumn{1}{c}{deep-only} & \multicolumn{2}{c}{deep/shallow ratio} \\
\cmidrule(lr){2-3}\cmidrule(lr){4-4}\cmidrule(lr){5-5}\cmidrule(lr){6-7}
Model & \multicolumn{1}{c}{shallow} & \multicolumn{1}{c}{deep} & \multicolumn{1}{c}{on shallow} & \multicolumn{1}{c}{on deep} & \multicolumn{1}{c}{specialist} & \multicolumn{1}{c}{full} \\
\midrule
PFN & 20.58 & 30.26 & 25.72 & 32.70 & 1.27$\times$ & 1.47$\times$ \\
S-RecCNP & 23.46 & 26.52 & 24.53 & 30.39 & 1.24$\times$ & 1.13$\times$ \\
S-AttnCNP & 25.90 & 37.56 & 30.28 & 37.26 & 1.23$\times$ & 1.45$\times$ \\
\bottomrule
\end{tabular}
}
\label{tab:depth}
\end{table}

\textbf{Deep water is around $1.25\times$ harder for all three architectures.} The specialist-against-specialist ratio is clear: the two arms are matched in size and together cover the whole depth range. It is nearly the same for the three architectures, so the penalty is one they share.

\textbf{The other band helps asymmetrically.} Adding the shallow water deployments to a deep-only model reduces its deep water error by $7\%$ for the PFN, by $13\%$ for the S-RecCNP and not at all for the S-AttnCNP. Adding the deep water deployments to a shallow-only model reduces its shallow water error by $20\%$ for the PFN, by $14\%$ for the S-AttnCNP and by only $4\%$ for the S-RecCNP. The full-model ratios follow from this asymmetry. The two models built from transformer blocks gain far more in shallow water than in deep, so their full ratio rises above the specialist one; the recurrent model gains more in deep water, and its ratio falls below it. At matched data, the S-RecCNP is ahead of the PFN in both bands; the PFN overtakes it in shallow water only once the deep water deployments are added.

Pooled over both bands, the specialists score poorly (the deep-only PFN scores $78.21$ m overall, $126.29$ m in the shallow water it never saw); only the per-region split shows the same model $2.4$ m behind the full model on its own band. Since the deep-only and the full model see the same deep water deployments, both comparisons measure what the other band contributes, not how much deep water data the task needs.

The study trains three arms and evaluates them on one untouched held-out pool, so that only the training distribution moves.

Water depth is drawn uniformly over $30$-$120$ m, and the realized training set is flat: between $350$ and $384$ deployments in every $10$ m bin. A depth-balanced arm would therefore have reproduced the existing B2 runs, which serve as the \emph{full} arm at no extra cost.

Thresholding at $74.2$ m gives $1613$ shallow and $1587$ deep training deployments: disjoint, exhaustive, and matched in size to $1.6\%$. That matching is what makes the shallow arm a size control, and it is why the specialist ratio above is a clean comparison. Held-out deployments are labeled by the same threshold, so ``deep'' means one thing in the training arms and in the test buckets.

Finally, each arm is defined by the list of deployments on which it may train. The restriction acts on the training split alone, so validation and test are untouched by construction and every arm is scored on the same $800$ held-out environments. Table \ref{tab:depth} rests on eighteen runs, with three models in two new arms and three seeds each.

\section{Supplementary Diagnostic Curves}
\label{anx:curves}
\begin{figure}[tbp]
\centering
\includegraphics[width=0.7\linewidth]{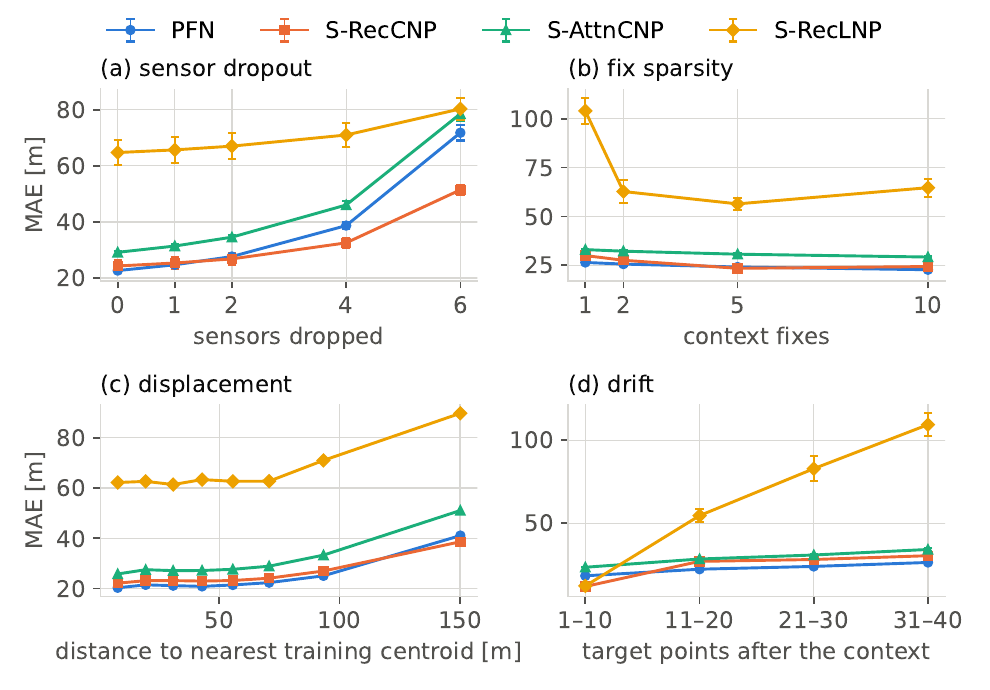}
\caption{B1 diagnostics, prefix regime: (a) hydrophones removed from the ten-element array, (b) position fixes in the context, (c) distance from the array centroid to the nearest training centroid, averaged in eight quantile bins, (d) blocks of ten target points after the context. MAE in meters, lower values are better; error bars are the sd over three training seeds. Every model keeps producing a position as sensors are removed (a), and the recurrent models lead only on the targets nearest the context (d).}
\label{fig:curves}
\end{figure}

Figure \ref{fig:curves} gathers four tests computed on B1 with the evaluation protocol of Section \ref{sec:protocol}, prefix regime. Each varies one condition of the evaluation, leaving the models untouched.

\textbf{Sensor dropout:} Hydrophones are removed from the ten-element array at evaluation time (panel a). Every model keeps producing a position, which a flat model, with an input tied to ten sensors, could not do at all; errors grow slowly for the first one or two sensors lost and steeply beyond four. The S-RecCNP degrades least, as expected of a model that also draws on the course of the track. The PFN degrades most steeply in relative terms: it loses only a few meters with one or two sensors removed, but its error more than triples with six.

\textbf{Fix sparsity:} The number of position fixes in the context is reduced from ten to one (panel b). Every model degrades. The PFN's lead over the S-RecCNP is largest at a single fix, although the S-RecCNP is marginally ahead at five, while its lead over the S-AttnCNP stays roughly constant.

\textbf{Displacement:} Held-out deployments are binned by the distance from their array centroid to the nearest training centroid (panel c). Every model's error grows with distance, most of the growth falling in the farthest third.

\textbf{Drift:} The targets are grouped in blocks of ten points by how far along the transit they lie after the context (panel d). The two recurrent models are the most accurate in the first block and the least stable after it: from the second block on the PFN is ahead of the S-RecCNP, and the S-RecLNP's error grows about ninefold by the last block. This is what a model that extrapolates the track from its last fixes would do, and it agrees with the order sensitivity of Section \ref{sec:b1}.

\clearpage
\bibliographystyle{elsarticle-harv}
\bibliography{references}

\end{document}